\documentclass[letterpaper]{article} %
\usepackage[preprint]{aaai2027} %
\usepackage[hyphens]{url} %
\usepackage{graphicx} %
\usepackage{natbib} %
\usepackage{caption} %
\usepackage{booktabs}
\usepackage{array}
\usepackage{tabularx}
\usepackage{amsmath}
\usepackage{amssymb}
\usepackage{xcolor}
\usepackage{colortbl}
\definecolor{TableRowBlue}{HTML}{EAF3FB}
\newcommand{\method}{MorEdit}
\newcommand{\task}{\textsc{ORIE}}
\newcommand{\dataset}{\textsc{ORIE-25K}}
\newcommand{\benchmark}{\textsc{ORIE}-Bench}
\newcommand{\tablebodyfont}{\small} %

\title{Ordinally Referenced Image Editing: \benchmark{} and the \method{}
Verification-Guided Agent}

\author{
Xiaohaoyang Lei\textsuperscript{1},
Kai Cheng\textsuperscript{2},
Haojie Li\textsuperscript{1},
Kai Ma\textsuperscript{3},
Cunjian Chen\textsuperscript{1}\corresponding
}
\affiliations{
\textsuperscript{1}Monash University\\
\textsuperscript{2}Southeast University\\
\textsuperscript{3}Duke University
}

\begin{document}

\maketitle

\begin{abstract}
Instruction-guided image editors can produce plausible results while changing
the wrong member of a repeated category. This failure reveals a gap in current
evaluation, which often overlooks whether the intended source instance was
edited. We formulate \textbf{Ordinally Referenced Image Editing (\task{})},
where targets are identified by category, spatial order, and rank, and
correctness jointly requires target assignment, edit fulfillment, content
preservation, and perceptual quality. We introduce \textbf{\dataset{}}, a multi-category
dataset, and \textbf{\benchmark{}}, a person-centered benchmark that evaluates both
individual criteria and their joint satisfaction. We further present
\textbf{\method{}}, a verification-guided agent that grounds ordinal referents,
performs localized edits, and uses structured quality assurance with bounded
recovery. Across single- and multi-target settings, \method{} achieves the
strongest joint success among the evaluated general-purpose and target-aware
editors. Ablation and transfer studies support its design and cross-category
behavior, while blinded human judgments corroborate the evaluation and favor
\method{}. Together, our framework makes source-relative target identity
measurable, advancing reliable image editing in scenes with repeated instances.
\end{abstract}

\section{Introduction}
\label{sec:introduction}

Recent advances in generative image modeling have enabled instruction-guided
synthesis. Representative models include Imagen~\citep{saharia2022imagen},
Stable Diffusion~\citep{rombach2022ldm}, FLUX.1
Kontext~\citep{labs2025fluxkontext}, and Qwen-Image~\citep{wu2025qwenimage}.
Text-guided editors further support local transformations
~\citep{brooks2023instructpix2pix,zhang2023magicbrush,zhao2024ultraedit}.
Yet when a scene contains several instances from the same category, a plausible
output may modify a distractor rather than the requested target. We refer to
this as incorrect instance selection in an otherwise plausible output. Users
can specify a repeated object by ordinal position without drawing a mask or
providing coordinates. This requires resolving the intended member and
detecting such errors in the final image.

Referring editors and editors for multiple instances improve control through
expressions, grounding, and segmentation
~\citep{liu2024referdiffusion,pathiraja2025refedit,jung2025rsie,
yang2025focus,liu2026mirage}. Their boxes and masks localize targets but do not
establish whether the visible change in the final image applies to the instance
identified relative to the source set. This motivates an evaluation endpoint
that is independent of the editing method and jointly assesses ordinal target
assignment, edit fulfillment, preservation, and perceptual quality on the final
output. An ordinal referent depends on the eligible category or row, direction,
and rank; misinterpretation can therefore switch identity without reducing
visual plausibility.

We formulate \emph{Ordinally Referenced Image Editing} (\task), which treats
identity relative to the source set as part of correctness in the final image.
Each clause specifies an eligible set, direction and rank, an authorized edit,
and preservation obligations. Strict requires all conditions jointly. Within
this contract, \task{} uses row-aware ordinality as a human-aligned abstraction
of source-relative identity in crowded scenes. It spans appearance and style,
apparel and accessories, expression, pose and action, and target-associated
removal while keeping identity evaluable in the final output. We construct
\dataset{} with 25,652
records spanning 79 categories and divide it
into training, validation, and test splits. Its reserved test split yields
\benchmark{}, a benchmark centered on people with 718 queries that each specify
one target and 47 compound cases. We also propose \method{}, an image editing
agent guided by verification that decomposes referent, edit, and preservation
contracts before grounding, editing, and verification under bounded recovery.

\begin{figure*}[t]
  \centering
  \includegraphics[width=\textwidth]{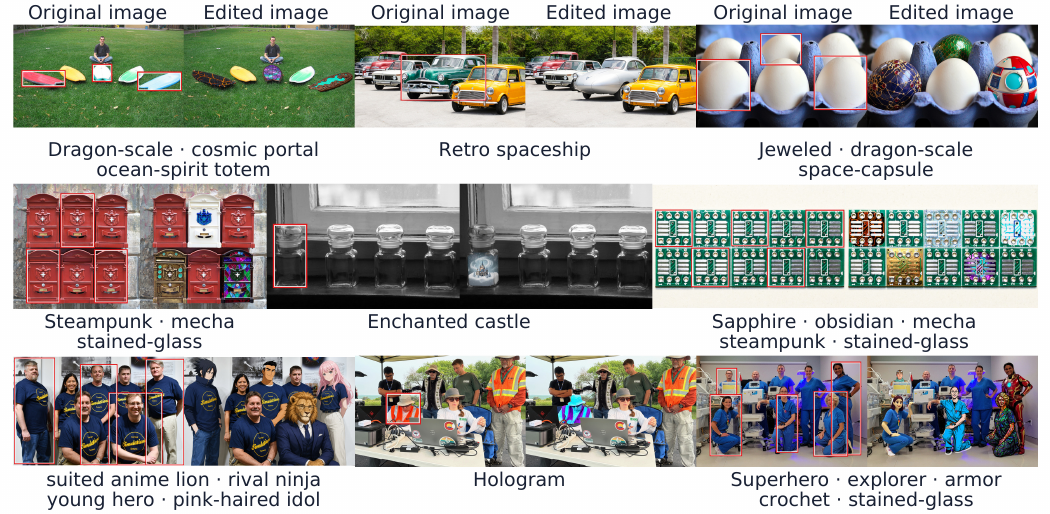}
  \caption{Representative \method{} successes in dense scenes containing
  repeated instances of one category. \benchmark{} reports target assignment,
  edit fulfillment, preservation, and perceptual quality with their Strict
  conjunction; the Compound view additionally reports All-Goals at the case
  level.}
  \label{fig:teaser}
\end{figure*}

Evaluation follows a non-oracle interface that separates tested editors from
benchmark annotations. Each editor receives only the source image and the
natural language instruction, whereas the evaluator alone uses the source
instance inventory and resolved ordinal targets. Methods may adopt any internal
representation and need not expose boxes, masks, or localization traces,
because correctness is judged from the final image. For Compound instructions,
the evaluator resolves every clause against the same source inventory, and
All-Goals succeeds only when all clauses satisfy the complete endpoint in one
shared output.

Our contributions are:
\begin{itemize}
    \item We formulate \task{} with a method-independent endpoint that jointly
    evaluates target assignment, edit fulfillment, preservation, and perceptual
    quality in the final image.
    \item We introduce \method{}, a verification-guided editing agent combining
    ordinal grounding, structured verification, and bounded recovery.
    \item We construct \dataset{} and derive the person-centered \benchmark{}
    with Single and Compound views.
    \item Experiments evaluate joint performance on ordinal editing, component
    contributions, cross-category transfer, and agreement with blinded human
    judgments.
\end{itemize}

\section{Related Work}
\label{sec:related}

\paragraph{Instruction and referring editing.}
Editors that follow instructions support image manipulation from natural
language prompts~\citep{brooks2023instructpix2pix}, while referring editors select
objects through expressions or segmentation
~\citep{liu2024referdiffusion,pathiraja2025refedit,yang2025focus}. The \task{}
endpoint tests whether the final visible edit applies to an ordinal target
defined relative to the source candidate set while fulfillment and preservation
hold, without requiring methods to expose geometry.

\paragraph{Editing datasets, benchmarks, and evaluation.}
Editing resources include manually annotated instruction data and instruction
corpora at scale
~\citep{zhang2023magicbrush,zhao2024ultraedit}, referring benchmarks, and
multidimensional or explainable evaluation
~\citep{pathiraja2025refedit,wang2026i2ibench,ku-etal-2024-viescore}.
\dataset{} instead specifies candidate inventories, pairings of ordinal
targets with edits, and preservation contracts before generation. The resulting
\benchmark{} reports target attribution from the final image, edit fulfillment,
preservation, and perceptual quality, plus their Strict conjunction. Compound
All-Goals accepts only cases in which all requested edits pass.

\paragraph{Referring to multiple instances and people.}
\citet{liu2023gres} formulate Generalized Referring Expression Segmentation
(GRES), in which an expression may refer to zero, one, or multiple regions, and
introduce gRefCOCO for this setting; Referring to Any Person introduces HumanRef for
richer descriptions and resolving multiple people~\citep{jiang2025humanref}.
\task{} instead selects one target by ordering an eligible subset or row and
maintains that identity through editing. Compound binds distinct edits to
multiple targets; the benchmark centered on people also evaluates target
identity and preservation of other instances.

\paragraph{Editing agents with verification.}
Multimodal agents support tool coordination, planning, decomposition,
diagnosis, and refinement guided by evaluators
~\citep{wang2024genartist,chen2024restoreagent,yeh2026xplanner,
shen2026agenticretoucher,lin2026jarvisevo}. \method{} extends this line by
separating referent, edit, and preservation states, routing each typed failure
to the corresponding bounded grounding, masking, or editing recovery action,
and retaining an incumbent during recovery.

\section{Dataset: \dataset}
\label{sec:data}

\subsection{Source-Aware Construction}

\begin{figure}[!b]
  \centering
  \includegraphics[width=0.91\columnwidth]{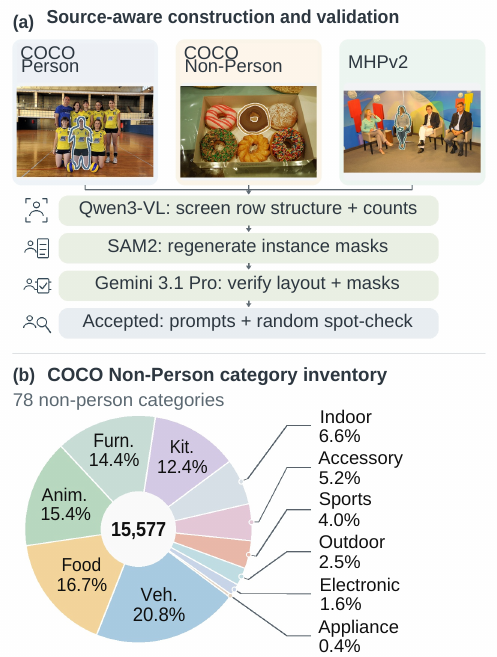}
  \caption{\dataset{} construction and coverage: (a) annotation pipeline by
  source; (b) COCO non-person source-image inventory across 78 categories,
  grouped semantically.}
  \label{fig:data}
\end{figure}

\dataset{} contains training, validation, and test records from three source
lineages. All records follow a common schema that associates each image and mask
with an ordinal prompt~\citep{zhao2018mhp,lin2014coco}; test records reserved for
evaluation define \benchmark{}. Table~\ref{tab:dataset-overview} and
Figure~\ref{fig:data} summarize sources, scale, construction, and coverage.

\begin{table}[!ht]
  \centering
  \begingroup
  \tablebodyfont
  \setlength{\tabcolsep}{0.6mm}
  \begin{tabular*}{\columnwidth}{@{\extracolsep{\fill}}lccc@{}}
    \toprule
    Source lineage & Records & Units & Dataset role \\
    \midrule
    MHPv2 & 2,518 & 13,208 & Person grounding \\
    COCO Person & 7,557 & 26,146 & Complex-scene supplement \\
    COCO Non-Person & 15,577 & 81,539 & Non-person breadth \\
    \midrule
    \dataset{} & 25,652 & -- & Unified ordinal corpus \\
    \bottomrule
  \end{tabular*}
  \endgroup
  \caption{\dataset{} source composition. Each record represents a screened
  source image.}
  \label{tab:dataset-overview}
\end{table}

Native annotations seed the candidate pool. Qwen3-VL~\citep{bai2025qwen3vl}
proposes spatial groups and ordinal structure for repeated categories. A
rule-governed protocol establishes reproducible targets in non-canonical
two-dimensional crowds while accounting for perspective and depth ordering,
occlusion, cross-row identity, and anchor-conditioned relational constraints.
SAM2~\citep{ravi2024sam2} regenerates each
instance mask, after which Gemini 3.1 Pro checks the predicted layout and
verifies that every mask corresponds to its source instance. Each accepted
target yields an image--mask pair with a source-relative ordinal prompt encoding
direction, rank, and any required spatial qualifier. Human quality control
complements the automated verification before release. Throughout
construction, we preserve provenance and split integrity. The manifests retain
source lineage, identifiers, and native split assignments, enforce
image-disjoint splits by assigning every source image to exactly one split, and
store the verified SAM2 regeneration as the released mask.

\begin{figure*}[t]
  \centering
  \includegraphics[width=\textwidth]{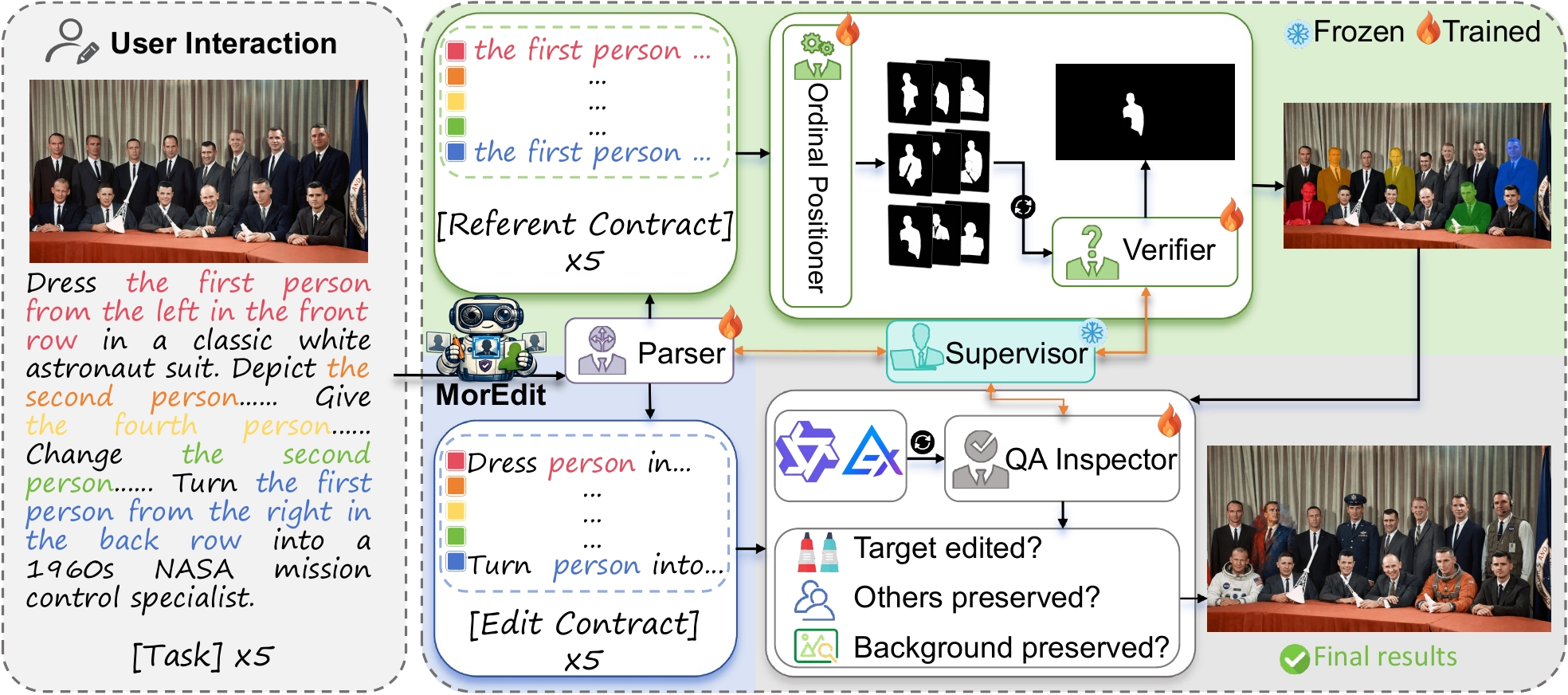}
  \caption{\method{} combines four specialists with a frozen advisory
  Supervisor; only its deterministic controller controls execution and acceptance.}
  \label{fig:method}
\end{figure*}

\subsection{Benchmark Construction from Test Records}
\label{sec:benchmark}

\benchmark{} is an evaluation overlay centered on people and derived from
\dataset{} test records reserved for evaluation. It instantiates
source-resolvable ordinal contracts with complete evaluator-side instance
inventories and attribution geometry. The Single Row view uses MHPv2 target
annotations, whereas the Row Qualified view uses human-reviewed COCO Person
spatial groupings. All attribution geometry is isolated from tested editors and
used only for evaluation.

The frozen overlay contains 718 Single queries and 47 Compound cases across 12
edit categories. Gemini 3.1 Pro generated candidate instructions under fixed
target contracts, followed by a separate contract-validation pass. Human
adjudication focused on semantically sensitive operations and resolved
identified ambiguities in target--instruction pairings before the overlay was
frozen.
Compound cases combine compatible contracts for distinct targets under jointly
satisfiable preservation obligations. The Single view
pools are image-disjoint, and benchmark source checksums do not appear in the
training or validation manifests. Together, these views evaluate target
resolution, edit fulfillment, and preservation.

\section{Method}
\label{sec:method}

\textbf{\method{}} introduces a verification architecture built on explicit
contracts, controlled state transitions, and targeted recovery for ordinal
editing. Unlike a direct tool cascade, it encodes
source-relative identity in immutable referent, edit, and preservation contracts
that govern source-anchored grounding, evolving-canvas editing,
verification-gated commitment, and typed recovery. This explicitly guards against target drift
and regression across Compound operations. Figure~\ref{fig:method} summarizes
four specialists for parsing, grounding, region verification, and QA. All are
trained on the \dataset{} training split, selected on validation, and never fit
to test records. Specialists emit typed predictions and failures; only the
deterministic controller maps them to bounded transitions and acceptance
decisions while retaining ownership of tools, budgets, state, and rollback. The
frozen Qwen3.5-4B Supervisor delegates parsing at episode initialization and
provides bounded advice at explicitly typed regional or QA conflicts; it
controls neither tools nor acceptance.

\paragraph{Contract and bounded state.}
The Qwen2.5-0.5B-Instruct Parser converts each clause from free text into an
explicit referent contract \(r_i\)
(category, eligible set, direction, and rank) and an edit contract \(o_i\);
the controller derives \(\Gamma_i\) from the schema without evaluator information.
The validated \(\mathcal C=((r_i,o_i,\Gamma_i))_{i=1}^{m}\) is an immutable
execution invariant; recovery reopens only downstream stages. The controller
stores source and current canvases, region evidence, candidates, QA records, and
budget. \(I_0\) anchors every clause's referent and grounding, whereas \(I_i\)
supports composition, QA, and non-regression. This dual-state design evaluates
the latest canvas without letting prior edits alter later candidate sets or ranks.
With \(I_1=I_0\), the controller enforces a fixed, non-recursive recovery budget
for every clause, replacing open-ended branching with typed recovery
transitions. Acceptance commits the next canvas; deferral or budget exhaustion
retains the incumbent and prior edits.

\begin{table*}[!t]
  \centering
  \begingroup
  \tablebodyfont
  \setlength{\tabcolsep}{1mm}
  \begin{tabular*}{\textwidth}{@{\extracolsep{\fill}}l*{16}{c}@{}}
    \toprule
    & \multicolumn{5}{c}{\textbf{Single: single-row}}
    & \multicolumn{5}{c}{\textbf{Single: row-qualified}}
    & \multicolumn{6}{c}{\textbf{Compound}} \\
    \cmidrule(lr){2-6}\cmidrule(lr){7-11}\cmidrule(lr){12-17}
    \textbf{Method}
    & \textbf{RR}$\uparrow$ & \textbf{EF}$\uparrow$
    & \textbf{CP}$\uparrow$ & \textbf{PQ}$\uparrow$
    & \textbf{Strict}$\uparrow$
    & \textbf{RR}$\uparrow$ & \textbf{EF}$\uparrow$
    & \textbf{CP}$\uparrow$ & \textbf{PQ}$\uparrow$
    & \textbf{Strict}$\uparrow$
    & \textbf{RR}$\uparrow$ & \textbf{EF}$\uparrow$
    & \textbf{CP}$\uparrow$ & \textbf{PQ}$\uparrow$
    & \textbf{T-Str.}$\uparrow$ & \textbf{All-G.}$\uparrow$ \\
    \midrule
    InstructPix2Pix
      & 73.7 & 4.15 & 26.7 & 5.88 & 9.8
      & 73.5 & 4.95 & 21.1 & 5.90 & 9.6
      & 73.9 & 3.23 & 16.7 & 5.01 & 5.9 & 2.8 \\
    MagicBrush
      & 76.5 & 4.84 & 21.7 & 5.90 & 10.2
      & 76.4 & 5.48 & 27.3 & 6.40 & 12.7
      & 76.2 & 3.42 & 16.5 & 5.04 & 7.3 & 4.3 \\
    Qwen-Image-Edit
      & 66.5 & 5.88 & 30.4 & 5.92 & 28.1
      & 64.5 & 5.69 & 32.5 & 5.94 & 30.1
      & 74.3 & 6.56 & 27.4 & 5.76 & 26.4 & 27.1 \\
    FLUX.2-dev
      & 71.2 & 6.11 & 53.4 & 7.73 & 45.1
      & 65.5 & 5.69 & 40.0 & 7.38 & 33.9
      & 78.1 & 6.97 & 42.4 & 6.72 & 40.4 & 38.4 \\
    \midrule
    RefEdit-SD3
      & 52.8 & 2.86 & 18.3 & 4.35 & 13.1
      & 50.0 & 2.69 & 14.6 & 4.56 & 8.5
      & 65.3 & 2.80 & 10.2 & 4.26 & 5.3 & 2.1 \\
    R-SIE
      & 75.0 & 4.20 & 26.0 & 5.85 & 8.5
      & 71.7 & 4.66 & 19.9 & 5.64 & 7.8
      & 77.9 & 3.30 & 15.8 & 5.04 & 4.3 & 2.1 \\
    IntentEdit
      & 74.0 & 5.77 & 53.4 & 7.68 & 39.4
      & 63.3 & 4.49 & 50.0 & 7.20 & 31.3
      & 78.9 & 5.28 & 36.0 & 6.64 & 22.1 & 15.7 \\
    MIRAGE
      & 83.8 & \textbf{6.95} & 78.0 & 8.35 & 65.7
      & 81.8 & 6.32 & 69.7 & 7.74 & 58.2
      & 85.6 & 6.53 & 50.3 & 6.72 & 44.8 & 38.3 \\
    \midrule
    \makebox[0pt][l]{%
      \color{TableRowBlue}%
      \raisebox{-\dp\strutbox}{%
        \rule{\textwidth}{\dimexpr\ht\strutbox+\dp\strutbox\relax}}}%
    \textbf{\method{} (Ours)}
      & \textbf{87.5} & 6.88 & \textbf{92.3} & \textbf{8.83} & \textbf{68.1}
      & \textbf{86.1} & \textbf{6.42} & \textbf{85.5} & \textbf{8.55} & \textbf{64.8}
      & \textbf{89.5} & \textbf{7.08} & \textbf{79.1} & \textbf{7.87}
      & \textbf{61.4} & \textbf{54.6} \\
    \bottomrule
  \end{tabular*}
  \endgroup
  \caption{\benchmark{} results. RR/EF/CP/PQ denote referential realization,
  edit fulfillment, content preservation, and perceptual quality. Strict
  requires \(RR=CP=1\) and \(EF,PQ\geq7\); T-Str. applies Strict separately to
  each target, and All-G. requires Strict for every target in a Compound output.
  Compound RR/EF/CP/T-Str. average over targets, whereas PQ and All-G. average
  over judged outputs. EF and PQ range from 0 to 10; all other entries are
  percentages.}
  \label{tab:main-results}
\end{table*}

\paragraph{Ordinal Positioner.}
The Ordinal Positioner resolves identity only from \((I_0,r_i)\); excluding edit
semantics prevents the requested transformation from biasing target selection.
It uses Qwen3-VL-8B-Instruct, a
vision-language model adapted with LoRA for grounding, to predict a box and a
point prompt~\citep{bai2025qwen3vl}. Frozen SAM2.1 Hiera-L expands these
predictions into region candidates conditioned on the point, the box, or both
prompts~\citep{ravi2024sam2}. The annotated inventory for that category is
available only to the evaluator and hidden at runtime.

\paragraph{Region Verifier.}
Region selection is verification-gated: a proposal ranker orders
\(\mathcal M_{i,t}\), after which a Qwen3-VL-8B LoRA trained for overlay
acceptance verifies the ranked candidates. Disagreement between proposal
ranking and overlay verification, or failure to validate a candidate, emits a
regional conflict for bounded recovery or deferral. Cross-prompt consistency
guards against mask drift; unresolved inconsistency emits \textsc{ReMask}. The
stage returns either a verified mask or a typed failure with provenance.

\paragraph{Local editing and composition.}
The frozen FLUX.2 [klein]-9B Editor receives \(\hat m_{i,t}\) together with
\((o_i,\Gamma_i)\) and edits a padded crop of \(I_i\).
Here \emph{local} denotes a responsibility boundary rather than an
appearance-only edit class: padding supports larger within-target pose or
action changes, while \(\Gamma_i\) constrains nonrequested content, protected
target attributes, and previously accepted edits. ORB feature matching with
RANSAC aligns the crop, while mask feathering confines composition; a failed
registration check blocks commitment and triggers bounded recovery. Typed recovery invalidates only the
diagnosed state: \textsc{ReEdit} retains grounding and region, \textsc{ReMask}
retains grounding, and \textsc{ReGround} reopens positioning without a full
restart. This selective invalidation preserves verified upstream evidence
instead of rerunning the full pipeline.

\paragraph{Structured verification and recovery.}
The QA Inspector serves as a commit gate, comparing each candidate with the current canvas, mask,
operation, and \(\Gamma_i\) using deterministic checks and a Qwen3-VL-8B LoRA
for structured QA. The deterministic branch returns a pass label, a typed
failure set, and measurements of change, preservation, spill, and registration.
The learned branch additionally receives a change heatmap and returns its own
pass label, failure family, and score. Matching failure diagnoses trigger the
corresponding \textsc{ReGround}, \textsc{ReMask}, or \textsc{ReEdit} recovery;
disagreements in either the pass decision or diagnosed failure family are routed
to bounded Supervisor advice, and unresolved conflicts defer commitment.

Let \(p^{\mathrm{det}}_{i,t}\) and \(p^{\mathrm{vlm}}_{i,t}\) be the two pass
labels. We set \(\mathrm{NR}_{i,t}=1\) iff protected content does not regress
relative to \(I_i\) and every earlier accepted clause still passes both QA
branches under its stored contract. Acceptance is:
\begin{equation}
 A_{i,t}=p^{\mathrm{det}}_{i,t}\land p^{\mathrm{vlm}}_{i,t}
          \land\mathrm{NR}_{i,t}.
 \label{eq:candidate-acceptance}
\end{equation}
Only gated candidates become \(I_{i+1}\); otherwise the incumbent is retained;
Supervisor advice and internal scores cannot override this decision. Runtime QA
remains separate from benchmark evaluation. Model and adapter revisions,
supervision derivations,
and recovery specifications are documented in the supplement.

\section{Experiments}
\label{sec:experiments}

\subsection{Experimental Setup}
\label{sec:experimental-setup}

\paragraph{Baselines.}
We evaluate benchmark performance, component contributions, transfer to
categories other than people, and robustness across ordinal depth.
General editors are InstructPix2Pix~\citep{brooks2023instructpix2pix},
MagicBrush~\citep{zhang2023magicbrush},
Qwen-Image-Edit~\citep{wu2025qwenimage}, and
FLUX.2-dev~\citep{flux-2-2025}. Editors with explicit target control are
RefEdit-SD3~\citep{pathiraja2025refedit}, R-SIE~\citep{jung2025rsie},
IntentEdit~\citep{zhang2026intentedit}, and MIRAGE~\citep{liu2026mirage}. In
all non-oracle evaluations, each editing method receives only the source image
and full instruction; evaluator boxes, masks, resolved targets, clause
decompositions, and diagnostics remain hidden. External methods use their
documented native interfaces. The appendix records the model release or
checkpoint and input resolution used for each method; its controlled
cost--performance analysis shows that \method{}'s gains cannot be explained by
increased computation alone. The complete-edit transfer
study compares \method{} with MIRAGE,
FLUX.2-dev, IntentEdit, and Qwen-Image-Edit, the four baselines with the highest
Single Strict scores in both primary views, selected before the transfer
outcomes were inspected.

\paragraph{Evaluation protocol and metrics.}
Following a uniform, method-independent validity protocol, primary and
ablation estimates condition on outputs with valid judgments, with ablations
using one observation per output. The supplement reports coverage,
excluded-outcome accounting, and fixed-denominator sensitivity bounds.
Confidence intervals use 10,000 bootstrap resamples clustered by source image
for Single and by base case for Compound. Frozen outputs are scored independently
of runtime QA: Gemini 3.1 Pro evaluates benchmark and ablation outputs, whereas
GPT-5.6-sol evaluates transfer under rubrics and thresholds fixed before
comparison. We further conduct a cross-model robustness audit in which GPT-5.5
independently re-evaluates a substantial fraction of frozen outputs in settings
with model-family overlap. This cross-family audit complements role separation
as a robustness check on evaluator choice.

\begin{figure*}[!t]
  \centering
  \includegraphics[width=\textwidth]{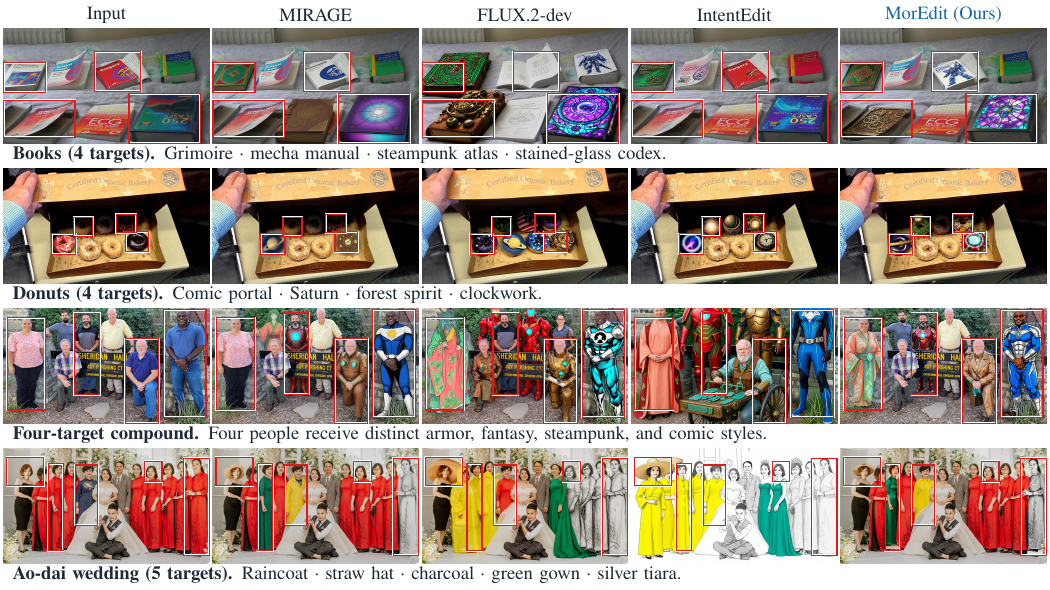}
  \caption{Qualitative comparison of three high-scoring models on diagnostic
  multi-target cases with a shared input. Each method
  receives only the source image and full instruction under its documented
  native configuration; boxes, masks, decompositions, and diagnostics are
  available only to the evaluator. Red boxes mark targets.}
  \label{fig:qualitative}
\end{figure*}

\begin{table*}[!t]
  \centering
  \begingroup
  \tablebodyfont
  \setlength{\tabcolsep}{0.9mm}
  \begin{tabularx}{\textwidth}{@{}>{\raggedright\arraybackslash}p{0.19\textwidth}*{9}{>{\centering\arraybackslash}X}@{}}
    \toprule
    \textbf{Variant} & \textbf{S-RR}$\uparrow$ & \textbf{S-EF}$\uparrow$
    & \textbf{S-CP}$\uparrow$ & \textbf{S-Strict}$\uparrow$ & \(\Delta_S\)
    & \textbf{C-All-G.}$\uparrow$ & \(\Delta_C\)
    & \textbf{S-PQ}$\uparrow$ & \textbf{C-PQ}$\uparrow$ \\
    \midrule
    \rowcolor{TableRowBlue}
    Full & .872 & 6.775 & .907 & \textbf{.674} & --
      & \textbf{.546} & -- & 8.766 & 7.865 \\
    w/o Supervisor & .798 & 6.650 & .900 & .650 & +2.40
      & .507 & +3.90 & 8.720 & 7.760 \\
    w/o canonical. & .763 & 5.397 & .862 & .499 & \textbf{+17.50}
      & .348 & +19.80 & 8.184 & 6.908 \\
    w/o Gnd. LoRA & .804 & 5.874 & .867 & .540 & +13.40
      & .345 & +20.10 & 8.157 & 7.007 \\
    w/o mask ver. & .821 & 5.818 & .889 & .536 & +13.80
      & .291 & +25.50 & 8.209 & 6.879 \\
    w/o ORB reg. & .815 & 5.893 & .863 & .533 & +14.10
      & .343 & +20.30 & 8.042 & 6.736 \\
    w/o retry & .819 & 5.828 & .879 & .546 & +12.80
      & .286 & \textbf{+26.00} & 8.300 & 6.864 \\
    \bottomrule
  \end{tabularx}
  \endgroup
  \caption{Component ablations. The \(\Delta\) columns report gaps from Full
  for Single Strict and Compound All-Goals.}
  \label{tab:ablation}
\end{table*}

\begin{table}[!t]
  \centering
  \begingroup
  \tablebodyfont
  \setlength{\tabcolsep}{0.3mm}
  \begin{tabularx}{\columnwidth}{@{}>{\raggedright\arraybackslash}p{0.23\columnwidth}*{4}{>{\centering\arraybackslash}X}@{}}
    \toprule
    \textbf{Grounder} & \textbf{Box IoU}$\uparrow$ & \textbf{R@.5}$\uparrow$ & \textbf{R@.7}$\uparrow$ & \textbf{TDLA-B}$\uparrow$ \\
    \midrule
    Generic VLM & .613/.620 & .792/.820 & .778/.811 & .732/.745 \\
    Positioner & \textbf{.719/.731} & \textbf{.833/.868} & \textbf{.814/.828} & \textbf{.784/.802} \\
    \midrule
    \multicolumn{2}{@{}l}{\textbf{Grounder + selector}} & \mbox{\textbf{Mask IoU}$\uparrow$} & \textbf{Sel@.5}$\uparrow$ & \mbox{\textbf{TDLA-M}$\uparrow$} \\
    \midrule
    \multicolumn{2}{@{}l}{Generic VLM + score-based} & .743/.779 & .765/.800 & .765/.800 \\
    \multicolumn{2}{@{}l}{Generic VLM + align.} & .719/.755 & .742/.782 & .742/.782 \\
    \addlinespace[1pt]
    \multicolumn{2}{@{}l}{Positioner + score-based} & \textbf{.767/.790} & \textbf{.787/.812} & \textbf{.787/.812} \\
    \multicolumn{2}{@{}l}{Positioner + align.} & .758/.781 & .780/.796 & .780/.796 \\
    \bottomrule
  \end{tabularx}
  \captionof{table}{Pre-edit transfer across 663 targets and 42 categories.
  Pairs give query micro and category macro averages; Positioner denotes our
  ordinal grounder.}
  \label{tab:cross-category}

  \vspace{4pt}
  \setlength{\tabcolsep}{1mm}
  \begin{tabularx}{\columnwidth}{@{}l*{3}{>{\centering\arraybackslash}X}@{}}
    \toprule
    \textbf{Method} & \textbf{TBR}$\uparrow$ & \textbf{ECR}$\uparrow$ & \textbf{SSR}$\uparrow$ \\
    \midrule
    \rowcolor{TableRowBlue}
    \textbf{MorEdit} & \textbf{.930/.920} & .690/.680 & \textbf{.580/.562} \\
    MIRAGE & .910/.919 & .660/.623 & .560/.552 \\
    FLUX.2-dev & .850/.859 & \textbf{.700/.688} & .050/.037 \\
    IntentEdit & .740/.734 & .530/.495 & .090/.054 \\
    Qwen-Image-Edit & .660/.643 & .500/.490 & .000/.000 \\
    \bottomrule
  \end{tabularx}
  \captionof{table}{Transfer of complete edits (50 scenes; 100 targets; 44
  categories). Pairs report micro averages over queries and macro averages over
  categories.}
  \label{tab:edit-intent-generalization}
  \endgroup
\end{table}

\label{sec:evaluation-metrics}

For output \(b\) with \(m_b\) requested operations, binary Referential
Realization \(\mathrm{RR}_{bi}\) indicates whether operation \(i\) visibly
reaches the intended ordinal target; Edit Fulfillment
\(\mathrm{EF}_{bi}\in[0,10]\) scores its completeness; binary Content
Preservation \(\mathrm{CP}_{bi}\) indicates preservation outside the authorized
edit; and Perceptual Quality
\(\mathrm{PQ}_{b}\in[0,10]\) scores the final image. At the prespecified 7/10
operating point, the joint endpoints are:
\begin{equation}
\begin{aligned}
 &\mathrm{Strict}_{bi}
 =\mathrm{RR}_{bi}\,\mathbf 1[\mathrm{EF}_{bi}\geq7]\,
   \mathrm{CP}_{bi}\,\mathbf 1[\mathrm{PQ}_{b}\geq7],\\
 &\mathrm{AllGoals}_{b}
 =\prod_{i=1}^{m_b}\mathrm{Strict}_{bi}.
\end{aligned}
\raisetag{15pt}
\label{eq:benchmark-endpoints}
\end{equation}
Thus All-Goals succeeds only when every requested operation is Strict on the
same final image. Single estimates are averaged over queries. For Compound
cases, RR, EF, CP, and target-level Strict are averaged over requested
operations, whereas All-Goals and PQ are averaged over judged outputs. Geometry
diagnostics report target Box and Mask IoU, fixed-pool recall
R@.5/.7, selected-mask success Sel@.5, and TDLA-B/M, which require target IoU
of at least .5 and greater overlap with the target than with every distractor.
For complete-edit
transfer, Target Binding Rate (TBR) measures correct target binding, Edit
Completion Rate (ECR) additionally requires \(\mathrm{EF}\geq7\), and Strict
Success Rate (SSR) also requires preservation and \(\mathrm{PQ}\geq7\).
Reported pairs give query micro and category macro averages. Aggregation,
diagnostic, and transfer equations appear in the supplement.

\subsection{Quantitative Evaluation}
\label{sec:quantitative-evaluation}

\paragraph{Benchmark performance and component ablations.}
Compound editing is the primary \task{} stress test: one output must preserve
target binding while satisfying multiple edit and preservation contracts.
\method{} attains 54.6 All-Goals versus 38.3 for MIRAGE (+16.3 points), far
above its 2.4/6.6-point Single Strict margins, and exceeds FLUX.2-dev by 16.2
points. Each of the 47 Compound base cases is a dense multi-target instance:
target-level Strict scores individual obligations, whereas All-Goals requires
joint success in one final image. Across views, \method{} leads 15 of 16
outcomes, with the sole exception of Single Row EF. Higher RR and CP point
estimates reflect more frequent target realization and preservation, while
Strict and All-Goals show that these requirements are met jointly rather than
only in isolation. On Single Strict, \method{} exceeds FLUX.2-dev by 23.0 and
30.9 points across the two views, so its advantage is not confined to Compound
cases.

Table~\ref{tab:ablation} reports one-at-a-time ablations of the Supervisor,
canonicalization, grounding adaptation, mask verification, registration, and
bounded recovery. Across 718 Single queries (552 Single Row and 166 Row Qualified) and judged
Compound outputs, the full system obtains a pooled Single RR of .872; every
ablated variant has a lower RR point estimate.
Relative to the full system, Single Strict is lower by 2.4--17.5 points and
Compound All-Goals by 3.9--26.0 points, with a larger Compound gap for every
component. The no-canonicalization variant produces the largest Single gap,
consistent with canonicalization stabilizing source-relative target identity,
whereas no-retry produces the largest Compound gap, consistent with failures
propagating across operations. The uniformly larger Compound gaps collectively
support the contract, verification, and recovery stages as a coordinated design.

\paragraph{Generalization across non-person categories.}
We evaluate transfer beyond person-centered spatial organizations with image-
and target-disjoint data while allowing semantic-category overlap. The COCO
study contains 663 ordinal targets from 131 held-out
images spanning 42 non-person categories. Under a shared candidate budget,
Table~\ref{tab:cross-category} reports micro and macro results for grounding,
proposal, and region selection. The Ordinal Positioner has higher point
estimates on every reported metric: micro Box IoU increases from .613 to .719,
TDLA-B from .732 to .784, and score-based selection reaches .767 Mask IoU and
.787 Sel@.5/TDLA-M. Consistent micro and macro gains across every metric indicate that the
targeting advantage is not concentrated in a few frequent categories,
supporting transfer to unseen instances and scene configurations.

The complete-edit study uses 50 scenes and 100 queries (two per scene) spanning
44 categories. Using the same source images
and task instructions across methods, \method{} records the highest SSR and TBR
estimates (.580/.562 and
.930/.920); its SSR is 2.0/1.0 points above MIRAGE. FLUX.2-dev has the highest
ECR estimates (.700/.688) but only .050/.037 SSR, illustrating the gap between
marginal completion and joint success. Together, Tables~\ref{tab:cross-category}
and \ref{tab:edit-intent-generalization} support targeting transfer and bounded
complete-edit transfer.

\paragraph{Ordinal rank analysis.}
Figure~\ref{fig:ordinal-depth} stratifies Single Row Strict by the ordinal
rank of the target within its eligible row. Higher ranks require locating a
target after more preceding eligible instances while maintaining the row
constraint, which increases the scope for counting and binding errors. Strict
point estimates generally decline with rank across methods. \method{}
nevertheless records the highest estimates at ranks 2, 3, and 4+, suggesting
that its relative advantage extends beyond early positions. Because ranks 3
and 4+ contain fewer queries, their intervals are wider; comparisons in these
bins should therefore be interpreted cautiously.

\subsection{Qualitative and Human Evaluation}
\label{sec:qualitative-evaluation}
\label{sec:human-evaluation}

Figure~\ref{fig:qualitative} complements the aggregate evaluation with
diagnostic multi-target examples illustrating target-binding and preservation
behavior across methods. Marked targets show whether each edit reaches its
intended instance while protected content remains unchanged. These cases are
separate from the scored benchmark and serve as diagnostic illustrations rather
than aggregate evidence.

\begin{figure}[!t]
  \centering
  \begin{minipage}{\columnwidth}
    \centering
    \begingroup
    \tablebodyfont
    \setlength{\tabcolsep}{2.6pt}
    \begin{tabular*}{\columnwidth}{@{\extracolsep{\fill}}lccccc@{}}
      \toprule
      Preference & $\gg$ & $>$ & $\approx$ & $<$ & $\ll$ \\
      \midrule
      Person & 30.0\% & 44.8\% & 16.8\% & 6.0\% & 2.4\% \\
      Non-person & 28.0\% & 36.8\% & 20.8\% & 9.6\% & 4.8\% \\
      \textbf{Overall} & \textbf{29.0\%} & \textbf{40.8\%}
        & \textbf{18.8\%} & \textbf{7.8\%} & \textbf{3.6\%} \\
      \bottomrule
    \end{tabular*}
    \endgroup
    \captionof{table}{Blinded preference distribution for \method{} relative to
    MIRAGE over 500 valid ratings. Columns range from much better to much worse.}
    \label{tab:human-preference}
  \end{minipage}

  \vspace{4pt}
  \begin{minipage}{\columnwidth}
    \centering
    \includegraphics[width=0.78\columnwidth]{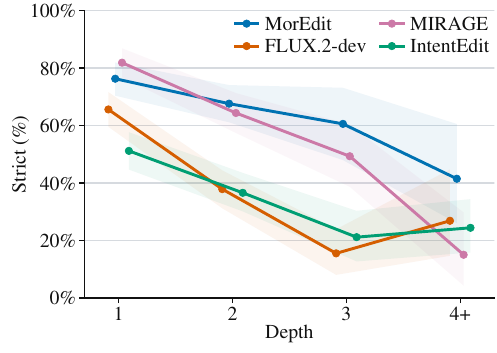}
    \caption{Strict (\%) by ordinal rank \(k\) within its eligible row on 552
    queries in the Single Row view (bins 1/2/3/4+:
    \(n=218/218/74/42\); 4+ pools \(k\geq4\)). Bands are 95\% intervals from
    10,000 resamples clustered by source image.}
    \label{fig:ordinal-depth}
  \end{minipage}
\end{figure}

A blinded pairwise study compares \method{} with MIRAGE on 100 image pairs,
evenly split between person and non-person cases. Five raters independently score each
pair for target binding, fulfillment, preservation, and overall preference,
producing 500 individual ratings; no rating was marked Cannot Judge. At the image-pair
level, majority judgments agree with Gemini Strict in 87\% of judgeable
comparisons.
Table~\ref{tab:human-preference} reports the five-level preference distribution.
Overall, 69.8\% of the ratings indicated a preference for \method{}; the
corresponding preference rates were 74.8\% for person cases and 64.8\% for
non-person cases. The agreement result supports the automatic endpoint's
alignment with human judgments, while preference in both subsets indicates that
\method{}'s perceived advantage is not confined to the person-centered
benchmark.

\section{Conclusion}
\label{sec:conclusion}

We formulate \task{}, build \dataset{} and \benchmark{}, and propose
\method{}, a verification-guided agent that anchors source-relative identity
through verification-gated execution and typed recovery. Our evaluation exposes
wrong-instance edits and partially fulfilled instructions that standard editing
scores can miss. \method{} has the highest point estimate on 15 of 16 main-table outcomes;
transfer and blinded evaluation further support non-person targeting and
agreement with human judgments.

\clearpage
\bibliography{references}

\end{document}